\documentclass[letterpaper, 10 pt, conference]{ieeeconf}  %

\IEEEoverridecommandlockouts                              %
\usepackage[utf8]{inputenc}

\usepackage[T1]{fontenc}
\usepackage{graphicx}
\usepackage{amsmath,amssymb}
\usepackage{booktabs}
\usepackage[table]{xcolor}
\usepackage{multirow}
\usepackage{threeparttable}
\usepackage{algorithm}
\usepackage{algpseudocode}
\definecolor{tbHead}{HTML}{F6E3DF}\definecolor{tbRef}{HTML}{F2F2F2}\definecolor{tbOurs}{HTML}{FDF8E3}
\definecolor{tbUp}{HTML}{F06838}\definecolor{tbDown}{HTML}{00B8D8}\definecolor{tbZero}{HTML}{8C8C8C}
\newcommand{\tbsmall}{\fontsize{6}{7}\selectfont}
\newcommand{\up}[1]{\textsuperscript{\tbsmall\color{tbUp}$\uparrow$#1}}
\newcommand{\down}[1]{\textsuperscript{\tbsmall\color{tbDown}$\downarrow$#1}}
\newcommand{\nochg}[1]{\textsuperscript{\tbsmall\color{tbZero}#1}}
\newcommand{\dngood}[1]{\textsuperscript{\tbsmall\color{tbUp}$\downarrow$#1}}
\newcommand{\upbad}[1]{\textsuperscript{\tbsmall\color{tbDown}$\uparrow$#1}}
\definecolor{tbSd}{HTML}{6E6E6E}\newsavebox{\sdbox}\newsavebox{\dlbox}
\newcommand{\sd}[2]{\sbox{\dlbox}{#2}\sbox{\sdbox}{\raisebox{-2.4pt}{\tbsmall\color{tbSd}$\pm$#1}}%
  \ifdim\wd\dlbox>\wd\sdbox\rlap{\usebox{\sdbox}}\usebox{\dlbox}\else\rlap{\usebox{\dlbox}}\usebox{\sdbox}\fi}
\newcommand{\sota}[1]{\textbf{#1}}
\newcommand{\second}[1]{\underline{#1}}

\newcommand{\ours}{\texttt{Toccata-WM}}
\newcommand{\oursim}{\texttt{Toccata-Sim}}
\newcommand{\nablamimic}{$\nabla$Mimic}
\newcommand{\nablapo}{$\nabla$PO}
\newcommand{\thickrule}{\noalign{\hrule height 1.2pt}}
\usepackage{cite}
\usepackage{url}
\usepackage{bm}
\usepackage{tikz}
\usetikzlibrary{arrows.meta,positioning,svg.path}
\usepackage{fontawesome5}
\usepackage{hyperref}   %
\definecolor{linkblue}{HTML}{0645AD}
\hypersetup{colorlinks=true, urlcolor=linkblue, linkcolor=black, citecolor=black}   %

\title{\LARGE \bf
Toccata: Scaling Dexterous Hand--Object Tracking\\
with Physics Simulation Gradients
}

\author{Tianhao Zang$^{1,*}$, Pengfei Zhou$^{2,3,*}$, Hanyu Zhou$^{2}$, Haidong Huang$^{4}$, Heng Zhang$^{5}$,\\ Haoyuan Chen$^{3}$, Hexin Wang$^{3}$, Shixuan Chen$^{6}$, Chengtai Li$^{6}$, and Wei Zhang$^{6}$%
\thanks{$^{*}$Equal contribution.}%
\thanks{$^{1}$University of Maryland, USA.}%
\thanks{$^{2}$National University of Singapore, Singapore.}%
\thanks{$^{3}$InfRec.}%
\thanks{$^{4}$New York University, USA.}%
\thanks{$^{5}$Carnegie Mellon University, USA.}%
\thanks{$^{6}$College of Information Science and Technology, Eastern Institute of Technology, Ningbo, P.~R.~China.}%
}

\makeatletter
\IEEEaftertitletext{%
  \vspace{-0.4em}%
  \begin{minipage}{\textwidth}\centering
    \includegraphics[width=\textwidth]{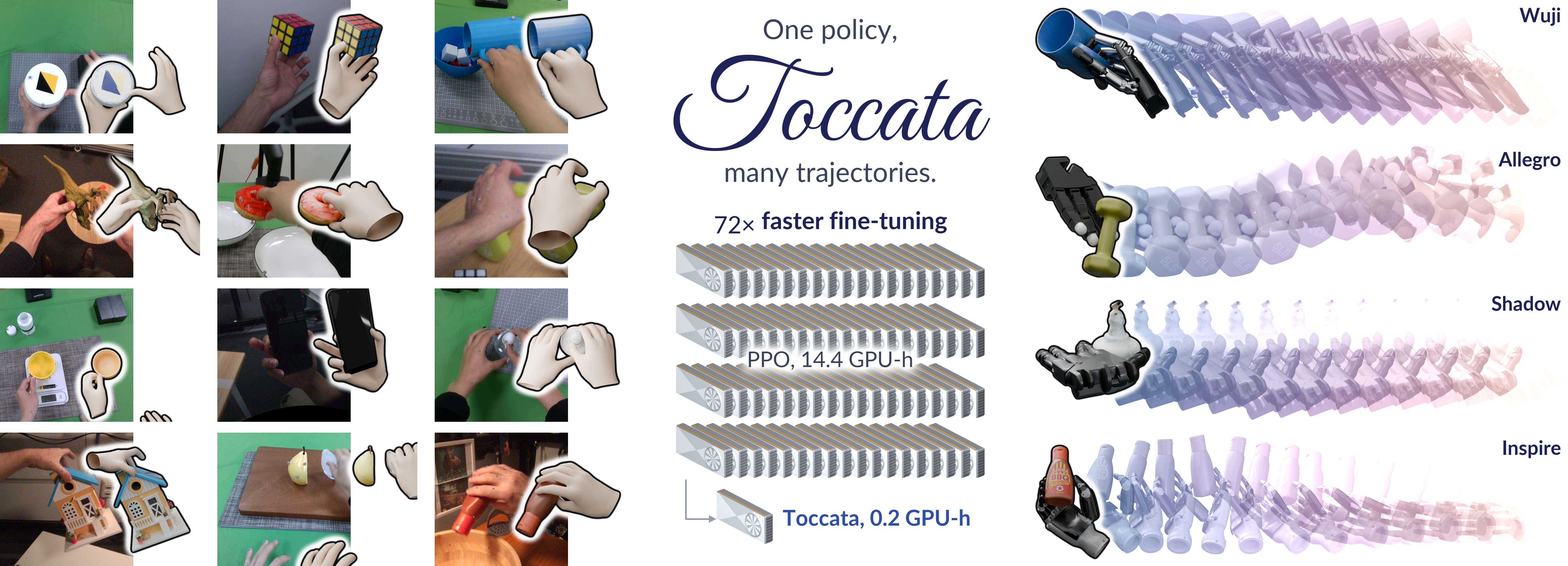}%
    \def\@captype{figure}%
    \caption{Toccata-WM learns one tracking policy from many human hand--object demonstrations (left: OakInk2 and HOT3D with re-rendered MANO hands; right: reference trajectories on four robot hands) and fine-tunes to PPO's final success with 72$\times$ less compute (center).}
    \label{fig:teaser}
  \end{minipage}\vspace{0.6em}}
\makeatother

\begin{document}

\maketitle
\thispagestyle{empty}
\pagestyle{empty}

\begin{abstract}
Learning robot dexterity from human hand--object interaction remains a central challenge.
Physics-based tracking makes human demonstrations executable, yet most trackers rely on reinforcement learning, whose compute grows with data, while exact simulator gradients vanish or explode at contact.
We introduce Toccata, a generalist dexterous hand--object tracking policy learned through physics simulation gradients from a learned world model (Toccata-WM) or a differentiable simulator (Toccata-Sim).
Rollouts start from states along the reference, so the hand needs no gradient before touch; through contact, a learned world model smooths gradients, while per-sample clipping bounds the extremes of exact simulator gradients.
We further introduce a phase-resolved gradient diagnostic and a randomized-dynamics evaluation on 1,944 trajectories.
Experiments show world-model gradients aligned with the simulator in every contact phase; both variants exceed PPO's success at a fraction of its compute, and Toccata-WM does so with up to 28$\times$ less compute, fine-tunes 72$\times$ faster and generalizes zero-shot better with more data.
See our project page at \url{https://toccata-dex.github.io}.
\end{abstract}

\section{INTRODUCTION}

Recent advances in humanoid motion tracking~\cite{deepmimic,beyondmimic} show that the compute wall of reinforcement learning can be removed: a state-of-the-art tracker trained for about 21,000 GPU-hours~\cite{sonic}, whereas SuperMimic matched it in three hours on one GPU through the gradients of a learned world model~\cite{supermimic}.
Extending this paradigm to dexterous hand--object interaction could let robots learn from human demonstrations, which are becoming abundant through motion-capture datasets~\cite{oakink2,hot3d} and hundreds of hours of egocentric video~\cite{egodex}.
Realizing this vision requires physics-based tracking: kinematic retargeting ignores forces and yields penetrating fingers and floating objects~\cite{spider}, so each demonstration must be reproduced by a controller in simulation~\cite{dexmimic,maniptrans}.

Recent trackers have progressed from per-trajectory policies and optimization~\cite{maniptrans,spider,quasisim} to generalist policies over hundreds or thousands of trajectories~\cite{dextrack,adadextrack,dexmimic}.
However, nearly all learn from scalar rewards with model-free reinforcement learning~\cite{ppo}, whose sampled gradients grow noisier with action dimension and horizon~\cite{suh2022}.
Cost therefore grows with the data, from minutes to tens of GPU-hours per trajectory~\cite{quasisim,maniptrans,dexmimic}.
We investigate what prevents physics simulation gradients, which tell each of the 52 bimanual joints which way to move, from replacing it.
We find that contact with an object the robot does not actuate is the key obstacle.
First, before touch the object ignores the hand, so its gradient cannot tell the hand where to reach.
Second, fingers switch contacts constantly, and each switch makes exact simulator gradients biased or explosive~\cite{suh2022}.
In our experiments, unclipped exact gradients~\cite{shac} yield almost zero success, and humanoid world-model gradients~\cite{supermimic}, applied unchanged, fall far short of reinforcement learning.

We introduce Toccata, a generalist dexterous hand--object tracking policy built on the insight that physics simulation gradients survive contact once contact is smoothed or their extremes are bounded.
Reinforcement learning copes with contact by averaging sampled contact modes~\cite{pang2023}; a learned world model smooths them without samples, since a neural network cannot represent contact discontinuities~\cite{pwm}, while per-sample clipping bounds the rare extremes of exact gradients~\cite{nablamimic}.
Toccata follows both routes and starts rollouts along the reference, so no gradient is needed before touch.
Toccata-WM backpropagates through an object-conditioned world model that accelerates the object only through predicted contact wrenches; its gradients agree with smoothed simulator gradients in all five contact phases.
Toccata-Sim brings the policy update of \nablamimic{}~\cite{nablamimic} to hand--object tracking, clipping each sample's exact simulator gradient and regressing the policy onto gradient-derived action targets.
On 50 hard bimanual trajectories, both Toccata-WM and Toccata-Sim surpass PPO in tracking success while using a fraction of PPO's compute.
Across training scales, both variants reach the reinforcement learning baseline's final success far sooner; Toccata-WM fine-tunes rapidly to unseen trajectories and improves zero-shot generalization as training data grow, whereas Toccata-Sim exceeds that baseline zero-shot.
These gains come from the gradients: training PPO on the same world model and removing per-sample clipping from Toccata-Sim both sharply degrade tracking success.

In summary, our contributions are threefold:
\begin{itemize}
\item We introduce Toccata, a generalist dexterous hand--object tracking policy trained with physics simulation gradients from an object-conditioned, contact-wrench world model (Toccata-WM) or a differentiable simulator (Toccata-Sim), both starting rollouts along the reference.
\item We introduce a phase-resolved gradient diagnostic and a randomized-dynamics evaluation on 1,944 trajectories over 107 objects, showing that world-model gradients pass through contact where unclipped exact ones do not.
\item We demonstrate higher tracking success than reinforcement learning at a fraction of its compute, with faster fine-tuning and stronger zero-shot generalization at scale.
\end{itemize}

\section{RELATED WORK}

\subsection{Reference tracking in physics simulation}
Physics-based optimization of retargeted human references raises object-pose ADD-AUC on OakInk from 11.0 to 48.8~\cite{spider}.
Per-trajectory trackers use residual reinforcement learning~\cite{maniptrans}, quasi-physical simulators~\cite{quasisim} or sampling~\cite{spider}, so their cost grows with the data.
Generalist trackers share one policy through reinforcement and imitation learning~\cite{dextrack}, specialist distillation~\cite{adadextrack} or reset allocation~\cite{dexmimic}, but still need days of multi-GPU training or stop at 500 of 1,944 benchmark trajectories.
Concurrent work trains hand--object retargeting through a differentiable world model~\cite{dexify} without a PPO comparison or gradient analysis.
Toccata keeps reference tracking but replaces the model-free signal with physics simulation gradients, compared with PPO in one simulator.

\subsection{Policy learning through differentiable dynamics}
First-order methods backpropagate the return through differentiable dynamics, where long horizons explode; SHAC truncates them with a critic~\cite{shac}, and a successor adds entropy~\cite{sapo}.
\nablamimic{}~\cite{nablamimic} makes exact gradients usable for humanoid tracking through per-sample clipping~\cite{abadi2016} and regression onto action targets~\cite{pods}, an update Toccata-Sim adopts; \nablapo{}~\cite{nablapo} extends it to more tasks.
Through learned models~\cite{pwm}, a humanoid tracker trains on one GPU but excludes object interaction~\cite{supermimic}, and a purely neural variant of QuasiSim fails~\cite{quasisim}.
Under contact, exact gradients are biased or high-variance~\cite{suh2022} and vanish before touch unless softened~\cite{diffmjx}, whereas smoothing, which reinforcement learning performs by sampling, makes contact optimizable~\cite{pang2023}.
Such gradients have moved objects in single-task hand experiments~\cite{sapo,diffmjx,nablaengine} and humanoid box carrying~\cite{nablapo}; Toccata applies them to generalist dexterous tracking and measures their fidelity per contact phase.

\subsection{Start-state distributions}
Reset distributions shape exploration: DexMimic adapts resets with a critic~\cite{dexmimic}; in Toccata-WM, failure-rate starts (FRS)~\cite{beyondmimic} outperform value-guided ones at every scale.
Toccata's starts also remove the need for gradients before touch.

\section{METHOD}

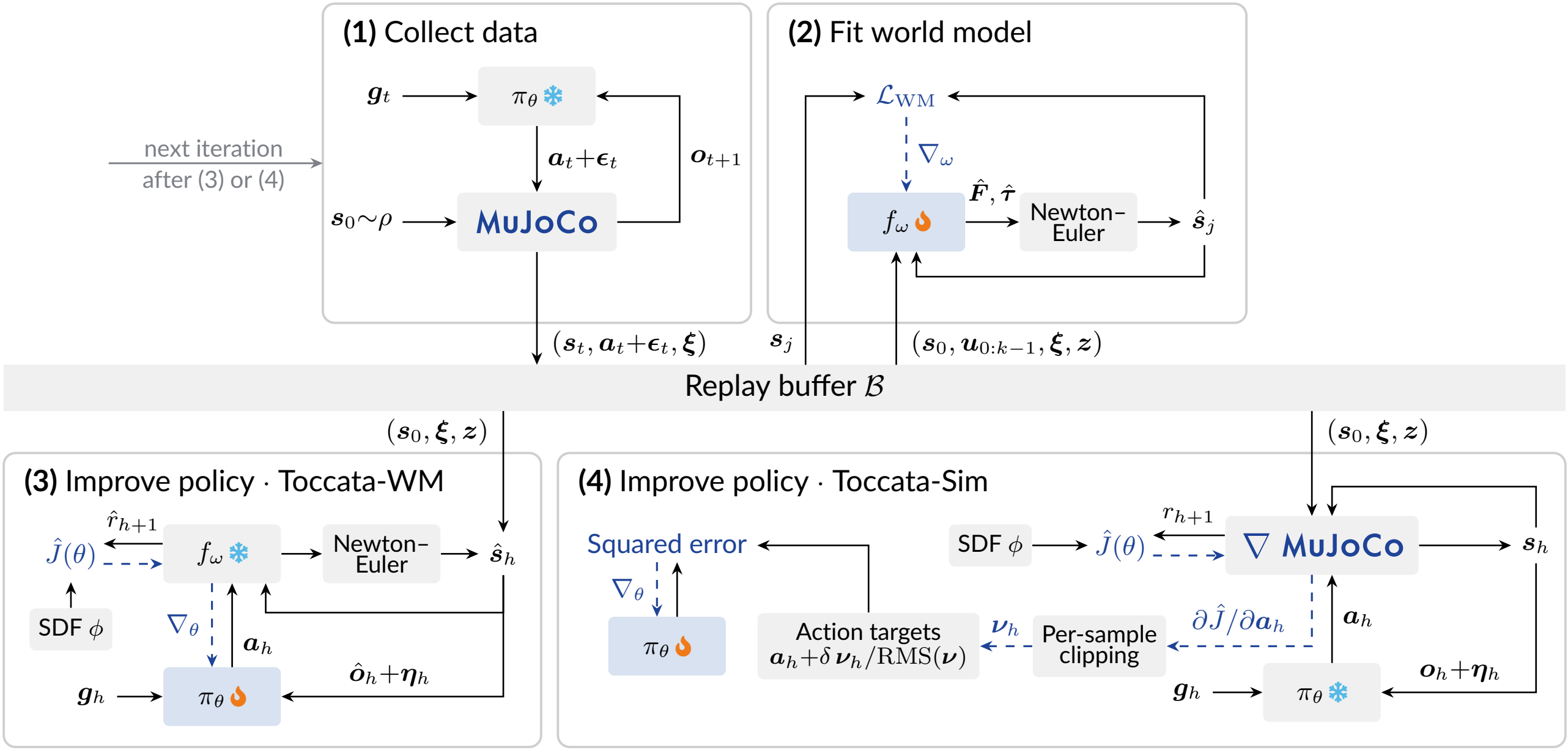
\begin{figure*}[t]
\centering
\resizebox{\textwidth}{!}{\definecolor{fwPanel}{HTML}{FFFFFF}\definecolor{fwPanelLine}{HTML}{CFCFCF}
\definecolor{fwGrey}{HTML}{F0F0F0}\definecolor{fwGreyLine}{HTML}{676767}
\definecolor{fwBlue}{HTML}{D8E2F0}\definecolor{fwBlueLine}{HTML}{1E4397}
\definecolor{fwIce}{HTML}{55B8E6}\definecolor{fwFire}{HTML}{EF7A1A}\definecolor{fwArrowGrey}{HTML}{7D8087}
\providecommand{\fwFrozen}{\,{\color{fwIce}\scriptsize\faSnowflake}}
\providecommand{\fwTrained}{\,{\color{fwFire}\scriptsize\faFire}}
\providecommand{\fwMuJoCo}[1]{%
 \begin{scope}[shift={(#1)}, xscale=0.10, yscale=-0.10, shift={(-300.75pt,-75.15pt)}, even odd rule]
 \fill[fwBlueLine] svg "M136.1,118.4l-19.7-47.3l-7.1,41.6H96.5l15.4-80.9l0,0L136.4,90l25.5-58.1l0,0l13.9,80.9H163l-6.3-41.6L136.1,118.4L136.1,118.4L136.1,118.4z";
 \fill[fwBlueLine] svg "M211.9,113.2c-4.5,0-8.6-0.9-12.1-2.6c-3.5-1.7-6.3-4.3-8.3-7.6c-2-3.4-3-7.5-3-12.3V55.2h13.6v34.1c0,2.8,0.4,5,1.1,6.7c0.7,1.7,1.8,3,3.3,3.9s3.2,1.3,5.3,1.3s3.9-0.4,5.3-1.3s2.5-2.2,3.3-3.9c0.7-1.7,1.1-4,1.1-6.8V55.2h13.6v35.5c0,4.8-1,9-3,12.3c-2,3.4-4.7,5.9-8.3,7.6C220.4,112.4,216.4,113.2,211.9,113.2L211.9,113.2z";
 \fill[fwBlueLine] svg "M260.1,113.6c-3,0-5.9-0.5-8.7-1.4c-2.8-0.9-5.3-2.4-7.6-4.2l6.1-10.8c1.6,1.3,3.1,2.3,4.5,2.9s2.9,1,4.2,1c1.9,0,3.5-0.4,4.6-1.2s1.9-2,2.4-3.7c0.5-1.7,0.8-4,0.8-6.9V36.1h13.3V90c0,5.3-0.7,9.7-2.2,13.2c-1.5,3.5-3.6,6.1-6.5,7.8C268.2,112.8,264.5,113.6,260.1,113.6L260.1,113.6z";
 \fill[fwBlueLine] svg "M325.8,113.2c-5.4,0-10.5-1.3-15.1-3.7c-4.6-2.5-8.4-6-11.1-10.5c-2.8-4.5-4.2-9.6-4.2-15.3s1.4-10.4,4.2-15c2.8-4.5,6.5-8.1,11.2-10.6c4.7-2.6,9.8-3.9,15.3-3.9c5.5,0,10.6,1.3,15.2,3.9c4.6,2.6,8.4,6.1,11.1,10.6c2.8,4.5,4.2,9.6,4.2,15.1s-1.4,10.6-4.2,15.1c-2.8,4.5-6.5,8-11.2,10.5C336.5,111.9,331.3,113.2,325.8,113.2L325.8,113.2z M325.8,100.9c3.2,0,6.1-0.7,8.6-2.2c2.6-1.5,4.6-3.5,6.1-6.1c1.5-2.6,2.2-5.5,2.2-8.7c0-3.2-0.7-6.1-2.2-8.7c-1.5-2.7-3.5-4.7-6-6.2s-5.4-2.3-8.6-2.3s-5.9,0.8-8.5,2.3c-2.6,1.5-4.6,3.6-6.1,6.2c-1.5,2.6-2.2,5.5-2.2,8.7s0.8,6.2,2.3,8.9c1.5,2.6,3.5,4.7,6.1,6.1C320.1,100.1,322.8,100.9,325.8,100.9L325.8,100.9z";
 \fill[fwBlueLine] svg "M408.1,113.6c-7.3,0-13.9-1.7-19.9-5.2c-6-3.5-10.7-8.2-14.2-14.2c-3.5-6-5.2-12.5-5.2-19.7s1.7-13.8,5.2-19.9c3.5-6.1,8.3-10.9,14.4-14.5c6.1-3.6,13-5.4,20.5-5.4c3.4,0,6.7,0.5,9.9,1.4c3.3,0.9,6.5,2.2,9.6,4l0.1,15.4c-3.2-2.8-6.5-4.8-9.8-6.2c-3.3-1.4-6.7-2.1-10.2-2.1c-4.8,0-9.2,1.2-13.2,3.6c-4,2.4-7.2,5.7-9.6,9.9c-2.4,4.2-3.5,8.8-3.5,13.8s1.2,9.4,3.5,13.5c2.4,4.1,5.5,7.3,9.6,9.7c4,2.4,8.5,3.6,13.4,3.6c2.6,0,5-0.3,7.1-0.8c2.1-0.5,4.1-1.4,6.2-2.7c2-1.2,4.2-2.9,6.7-5l-0.1,15.5c-3.1,1.7-6.4,3.1-9.9,4C415.1,113.2,411.6,113.6,408.1,113.6L408.1,113.6z";
 \fill[fwBlueLine] svg "M473.7,113.2c-5.4,0-10.5-1.3-15.1-3.7c-4.6-2.5-8.4-6-11.1-10.5c-2.8-4.5-4.2-9.6-4.2-15.3s1.4-10.4,4.2-15c2.8-4.5,6.5-8.1,11.2-10.6s9.8-3.9,15.3-3.9c5.5,0,10.6,1.3,15.2,3.9c4.6,2.6,8.4,6.1,11.1,10.6c2.8,4.5,4.2,9.6,4.2,15.1s-1.4,10.6-4.2,15.1c-2.8,4.5-6.5,8-11.2,10.5C484.4,111.9,479.3,113.2,473.7,113.2L473.7,113.2z M473.7,100.9c3.2,0,6.1-0.7,8.6-2.2c2.6-1.5,4.6-3.5,6.1-6.1c1.5-2.6,2.2-5.5,2.2-8.7c0-3.2-0.7-6.1-2.2-8.7c-1.5-2.7-3.5-4.7-6-6.2s-5.4-2.3-8.6-2.3c-3.2,0-5.9,0.8-8.5,2.3c-2.6,1.5-4.6,3.6-6.1,6.2c-1.5,2.6-2.2,5.5-2.2,8.7s0.8,6.2,2.3,8.9s3.5,4.7,6.1,6.1C468,100.1,470.7,100.9,473.7,100.9L473.7,100.9z";
 \end{scope}}
\fontencoding{T1}\fontfamily{lato-TLF}\selectfont
\begin{tikzpicture}[x=1cm, y=1cm, >={Stealth[length=4.2pt, width=3.6pt]}, font=\small,
  panel/.style={draw=fwPanelLine, fill=fwPanel, rounded corners=4pt, line width=0.8pt},
  grey/.style={draw=none, fill=fwGrey, rounded corners=2pt, minimum height=0.7cm, minimum width=1.4cm, inner xsep=4pt},
  blue/.style={draw=none, fill=fwBlue, rounded corners=2pt, minimum height=0.7cm, minimum width=1.4cm, inner xsep=4pt},
  flow/.style={->, line width=0.55pt}, grad/.style={->, dashed, draw=fwBlueLine, line width=0.65pt}, lab/.style={font=\small}]
\fill[fwGrey] (0,4.0) rectangle (18.6,4.55);   %
\node[font=\normalsize] at (9.3,4.275) {Replay buffer $\mathcal{B}$};
\begin{scope}[xshift=3.8cm, yshift=4cm]
\draw[panel] (0,1.05) rectangle (5.1,4.85);
\draw[panel] (5.3,1.05) rectangle (11.0,4.85);
\node[anchor=north west, font=\normalsize] at (0.12,4.79) {\textbf{(1)} Collect data};
\node[anchor=north west, font=\normalsize] at (5.42,4.79) {\textbf{(2)} Fit world model};

\node[grey] (pi1) at (2.55,3.75) {$\pi_\theta$\fwFrozen};
\node[grey, minimum width=1.9cm] (sim) at (2.55,2.25) {};                 %
\fwMuJoCo{sim.center}
\draw[flow] (0.95,3.75) -- (pi1.west); \node[lab, anchor=east] at (0.95,3.75) {$\bm g_t$};
\draw[flow] (0.95,2.25) -- (sim.west); \node[lab, anchor=east] at (0.95,2.25) {$\bm s_0{\sim}\rho$};
\draw[flow] (pi1.south) -- (sim.north) node[lab, midway, right] {$\bm a_t{+}\bm\epsilon_t$};
\draw[flow] (sim.east) -- (4.25,2.25) -- (4.25,3.75) -- (pi1.east); \node[lab, anchor=west] at (4.25,3.0) {$\bm o_{t+1}$};
\draw[flow] (sim.south) -- (2.55,0.55); \node[lab, anchor=west] at (2.6,0.8) {$(\bm s_t, \bm a_t{+}\bm\epsilon_t, \bm\xi)$};
\node[blue] (fw) at (6.95,2.25) {$f_\omega$\fwTrained};
\node[grey, align=center, font=\footnotesize, inner xsep=3pt] (ne) at (9.0,2.25) {Newton--\\[-2pt]Euler};
\draw[flow] (fw.east) -- (ne.west) node[midway, above=2pt, font=\footnotesize] {$\hat{\bm F}, \hat{\bm\tau}$};
\node[lab] (s2) at (10.5,2.25) {$\hat{\bm s}_j$};
\draw[flow] (ne.east) -- (s2.west);
\draw[flow] (s2.south) -- (10.5,1.6) -- (7.07,1.6) -- (7.07,1.9);
\node[text=fwBlueLine] (lwm) at (6.95,3.75) {$\mathcal{L}_{\mathrm{WM}}$};
\draw[grad] (lwm.south) -- (fw.north) node[midway, right, text=fwBlueLine] {$\nabla_\omega$};
\draw[flow] (5.75,0.55) -- (5.75,3.75) -- (lwm.west); \node[lab, anchor=east] at (5.75,0.8) {$\bm s_j$};
\draw[flow] (s2.north) -- (10.5,3.75) -- (lwm.east);
\draw[flow] (6.83,0.55) -- (6.83,1.9); \node[lab, anchor=west] at (6.88,0.8) {$(\bm s_0, \bm u_{0:k-1}, \bm\xi, \bm z)$};
\end{scope}
\draw[panel] (0,0) rectangle (6.4,3.5);
\node[anchor=north west, font=\normalsize] at (0.12,3.44) {\textbf{(3)} Improve policy $\cdot$ Toccata-WM};
\node[grey] (fw3) at (2.6,2.3) {$f_\omega$\fwFrozen};
\node[grey, align=center, font=\footnotesize, inner xsep=3pt] (ne3) at (4.5,2.3) {Newton--\\[-2pt]Euler};
\draw[flow] (fw3.east) -- (ne3.west);
\node[lab] (s3) at (5.95,2.3) {$\hat{\bm s}_h$};
\draw[flow] (ne3.east) -- (s3.west);
\draw[flow] (5.95,4.0) -- (s3.north); \node[lab, anchor=east] at (5.9,3.75) {$(\bm s_0, \bm\xi, \bm z)$};
\node[blue] (pi3) at (2.6,0.6) {$\pi_\theta$\fwTrained};
\draw[flow] (s3.south) -- (5.95,0.6) -- (pi3.east); \node[lab, anchor=south] at (4.6,0.6) {$\hat{\bm o}_h{+}\bm\eta_h$};
\draw[flow] (s3.south) -- (5.95,1.6) -- (3.12,1.6) -- (3.12,1.95);
\draw[flow] (1.35,0.6) -- (pi3.west); \node[lab, anchor=east] at (1.35,0.6) {$\bm g_h$};
\draw[flow] (2.72,0.95) -- (2.72,1.95) node[lab, pos=0.25, right] {$\bm a_h$};
\draw[grad] (2.48,1.95) -- (2.48,0.95) node[midway, left, text=fwBlueLine] {$\nabla_\theta$};
\node[text=fwBlueLine, inner ysep=4pt, inner xsep=2pt] (J) at (0.8,2.3) {$\hat J(\theta)$};
\draw[flow] (fw3.west |- 0,2.42) -- (J.east |- 0,2.42) node[midway, above, font=\footnotesize] {$\hat r_{h+1}$};
\draw[grad] (J.east |- 0,2.18) -- (fw3.west |- 0,2.18);
\node[grey, font=\footnotesize, inner xsep=3pt, minimum width=0.9cm, minimum height=0.5cm] (phi) at (0.8,1.4) {SDF $\phi$};
\draw[flow] (phi.north) -- (J.south);
\begin{scope}[xshift=3.8cm]
\draw[panel] (2.8,0) rectangle (14.8,3.5);
\node[anchor=north west, font=\normalsize] at (2.92,3.44) {\textbf{(4)} Improve policy $\cdot$ Toccata-Sim};
\node[grey, minimum width=2.3cm] (simD) at (11.9,2.4) {};
\coordinate (mjD) at ([xshift=0.25cm]simD.center);
\fwMuJoCo{mjD}
\node[text=fwBlueLine, font=\large] at ([xshift=-0.78cm]simD.center) {$\nabla$};
\node[lab] (s4) at (14.45,2.4) {$\bm s_h$};
\draw[flow] (simD.east) -- (s4.west);
\draw[flow] (s4.north) -- (14.45,3.1) -- (12.02,3.1) -- (12.02,2.75);
\draw[flow] (11.78,4.0) -- (11.78,2.75); \node[lab, anchor=west] at (11.83,3.75) {$(\bm s_0, \bm\xi, \bm z)$};
\node[grey] (pi4) at (11.9,0.65) {$\pi_\theta$\fwFrozen};
\draw[flow] (12.02,1.0) -- (12.02,2.05) node[lab, midway, right] {$\bm a_h$};
\draw[flow] (s4.south) -- (14.45,0.65) -- (pi4.east); \node[lab, anchor=south] at (13.55,0.65) {$\bm o_h{+}\bm\eta_h$};
\draw[flow] (10.6,0.65) -- (pi4.west); \node[lab, anchor=east] at (10.6,0.65) {$\bm g_h$};
\node[text=fwBlueLine, inner ysep=4pt, inner xsep=2pt] (J4) at (9.5,2.4) {$\hat J(\theta)$};
\draw[flow] (simD.west |- 0,2.52) -- (J4.east |- 0,2.52) node[midway, above, font=\footnotesize] {$r_{h+1}$};
\draw[grad] (J4.east |- 0,2.28) -- (simD.west |- 0,2.28);
\node[grey, font=\footnotesize, inner xsep=3pt, minimum width=0.9cm, minimum height=0.5cm] (phi4) at (7.95,2.4) {SDF $\phi$};
\draw[flow] (phi4.east) -- (J4.west);
\node[grey, align=center, font=\footnotesize, inner xsep=3pt] (clip) at (9.25,1.2) {Per-sample\\[-2pt]clipping};
\draw[grad] (11.78,2.05) -- (11.78,1.2) -- (clip.east) node[midway, above, text=fwBlueLine] {$\partial\hat J/\partial\bm a_h$};
\node[grey, align=center, font=\footnotesize, inner xsep=4pt] (tgt) at (6.5,1.2) {Action targets\\[-1pt]$\bm a_h{+}\delta\,\bm\nu_h/\mathrm{RMS}(\bm\nu)$};
\draw[grad] (clip.west) -- (tgt.east) node[midway, above, text=fwBlueLine] {$\bm\nu_h$};
\node[text=fwBlueLine] (lsim) at (4.1,2.4) {Squared error};
\draw[flow] (tgt.north) -- (tgt.north |- lsim.east) -- (lsim.east);
\node[blue] (pi5) at (4.1,1.2) {$\pi_\theta$\fwTrained};
\draw[flow] (4.22,1.55) -- (4.22,2.2);
\draw[grad] (3.98,2.2) -- (3.98,1.55) node[midway, left, text=fwBlueLine] {$\nabla_\theta$};
\end{scope}
\draw[->, draw=fwArrowGrey, line width=0.6pt] (1.25,6.95) -- (3.8,6.95);
\node[anchor=south, text=fwArrowGrey, font=\footnotesize, inner sep=2pt] at (2.5,6.95) {next iteration};
\node[anchor=north, text=fwArrowGrey, font=\footnotesize, inner sep=2pt] at (2.5,6.95) {after (3) or (4)};
\end{tikzpicture}}
\caption{Toccata training loops (Toccata-WM: (1)\,$\to$\,(2)\,$\to$\,(3); Toccata-Sim: (1)\,$\to$\,(4)): $\pi_\theta$ improves by backpropagating $\hat J(\theta)$ through frozen $f_\omega$ in (3) or the differentiable simulator with per-sample clipping and action targets in (4) (dashed: gradients; {\color[HTML]{55B8E6}\faSnowflake} frozen, {\color[HTML]{EF7A1A}\faFire} trained).}
\label{fig:framework}
\end{figure*}

Toccata-WM differentiates through a learned world model (Secs.~\ref{sec:wm}--\ref{sec:bptt}), Toccata-Sim through a differentiable simulator (Sec.~\ref{sec:sim}); both share the policy (Sec.~\ref{sec:policy}) and collection loop (Sec.~\ref{sec:loop}, Fig.~\ref{fig:framework}).

\subsection{Problem Formulation}\label{sec:formulation}
Given $N$ 50\,Hz retargeted reference trajectories $\mathcal{D}=\{\tau_i\}_{i=1}^{N}$, each frame $t\in\{0,\dots,T_i\}$ gives target wrist poses, finger joint angles and object poses (hats mark targets).
From each frame we derive ten keypoint targets $\hat{\bm y}_j$ per hand (fingertips and middle finger joints) and each fingertip's target signed distance $\hat\phi_j$ to the object surface (positive outside, negative inside).
The robot is one or two hands (Wuji by default: 20 finger joints, 6-DoF actuated wrist each) manipulating an unactuated object.
Tracking is a partially observable Markov decision process with simulator state $\bm s_t$ (hand and object poses and velocities), start-state distribution $\rho$ and discount $\gamma=0.99$.
Each episode randomizes a physics context $\bm\xi$ (object mass, center of mass, inertia and friction; hand joint offsets, gains and actuation delays) and encodes object geometry via a shape code $\bm z\in\mathbb{R}^{128}$, the principal-component projection of distances from 1,024 fixed basis points to the object surface~\cite{bps} (Fig.~\ref{fig:repr}(a)).
A deterministic policy $\bm a_t=\pi_\theta(\bm o_t,\bm g_t)$ acts on observation $\bm o_t$ and goal $\bm g_t$.
An episode fails ($d_t=1$, else $0$) if object position error $E_p>6$\,cm, orientation error $E_R>0.8$\,rad or either wrist's position error $E_w>10$\,cm; the survival weight $c_{t+1}=c_t(1-d_{t+1})$ ($c_{t_0}=1$)~\cite{supermimic} removes all reward thereafter.
Drawing $(i,t_0,\bm s_{t_0},\bm\xi)\sim\rho$ (trajectory, start frame, state and physics context), we maximize
\begin{equation}
J(\theta)=\mathbb{E}\Big[\sum_{t=t_0}^{T_i-1}\gamma^{\,t-t_0}\,c_t\,r_{t+1}\Big].
\label{eq:return}
\end{equation}

\subsection{Reference-Conditioned Tracking Policy}\label{sec:policy}
\begin{figure}[t]
\centering
\includegraphics[width=\columnwidth]{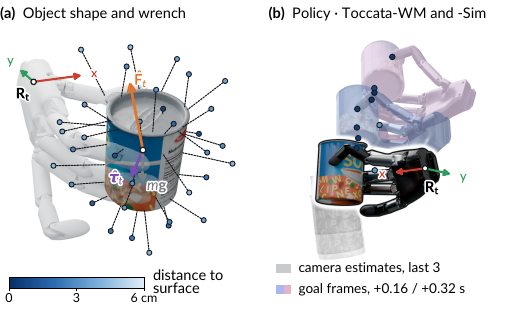}
\caption{Toccata representations: (a) basis-point shape code $\bm z$, Toccata-WM's predicted contact wrench $(\hat{\bm F}_t,\hat{\bm\tau}_t)$ and analytical gravity $m\bm g$ in heading frame $\bm R_t$; (b) delayed camera estimates and future goal frames.}
\label{fig:repr}
\end{figure}
\textbf{Observation and goal.}
The observation $\bm o_t$ stacks three control steps of noisy proprioception per hand: finger joint angles and velocities, wrist pose and velocities in the yaw-aligned heading frame, and the previous action.
Object pose enters only through a simulated 30\,Hz camera estimator with 50--90\,ms latency, bias, occlusion-dependent noise and occasional dropouts; $\bm o_t$ holds the three latest estimates and their ages (Fig.~\ref{fig:repr}(b)).
The goal $\bm g_t$ holds ten future reference frames 0.02--0.64\,s ahead (Fig.~\ref{fig:repr}(b)), $\bm z$ and the remaining frame count.

\textbf{Action.}
Each hand's action $\bm a_t\in[-1,1]^{26}$ adds a bounded residual to the next reference target $\hat{\bm u}_{t+1}$, giving actuator command $\bm u_t=\hat{\bm u}_{t+1}+\bm\delta_{\max}\odot\bm a_t$ (element-wise product with bounds $\bm\delta_{\max}$).
Position actuators with randomized delays track $\bm u_t$ in MuJoCo Warp~\cite{mujoco} every 20\,ms (2\,ms substeps).

\textbf{Reward.}
All trajectories and methods share one reward,
\begin{equation}
r_{t+1}=0.02\Big[\sum_{k}w_k\,K(e_k^2;\sigma_k)-0.1\,\|\bm a_t-\bm a_{t-1}\|^2-2\,q^{\mathrm{ex}}_{t+1}\Big],
\label{eq:reward}
\end{equation}
where the second term penalizes action jumps, $q^{\mathrm{ex}}_{t+1}$ penalizes finger joints outside their central 90\% range, and $K(e^2;\sigma)=0.7e^{-e^2/\sigma^2}+0.3e^{-e^2/(25\sigma^2)}$ pairs a narrow precision Gaussian with a broad $5\sigma$ kernel for large errors.
Errors $e_k$ ($\sigma_k$, $w_k$) cover object position (2\,cm, 2), orientation (0.3\,rad, 1), linear and angular velocities (0.25\,m/s and 3.14\,rad/s, 0.15 each), wrist pose (3\,cm and 0.3\,rad, 0.25 each), and mean keypoint error (10\% of hand length, 1).
For reference fingertips within 1\,cm of the object, a contact term penalizes the signed-distance-function (SDF) error $\phi(\bm y_j)-\max(\hat\phi_j,0)$ (1\,cm, 1), clamping negative targets to avoid penetration.

\textbf{Network.}
An encoder maps $\bm g_t$ to a 32-dimensional latent combined with $\bm o_t$ by a decoder into $\bm a_t$ (8.8\,M parameters); a critic $V_\psi$ estimates returns from true state and $\bm\xi$.

\subsection{Object-Conditioned Contact-Wrench World Model}\label{sec:wm}
Toccata-WM learns a differentiable dynamics model $\hat{\bm s}_{t+1}=f_\omega(\hat{\bm s}_t,\bm u_t,\bm\xi,\bm z)$ (hats on states mark predictions), a three-layer MLP (width 4,096) in the wrist heading frame that predicts each hand's one-step state change directly.
Instead of a direct object head that must learn gravity, inertia and kinematics from data, $f_\omega$ predicts accelerations $\hat{\bm f}_t=\hat{\bm F}_t/m$ and $\hat{\bm\alpha}_t=\bm I^{-1}\hat{\bm\tau}_t$ from the net hand-and-table contact wrench $(\hat{\bm F}_t,\hat{\bm\tau}_t)$ (Fig.~\ref{fig:repr}(a); mass $m$, inertia $\bm I$), plus a small pose correction, and integrates known physics analytically.
With heading-to-world rotation $\bm R_t$, world-frame inertia $\bm I_t$, object angular and center-of-mass velocities $\bm\Omega$ and $\bm v^{c}$, upward unit vector $\bm e_z$ and $\Delta t=20$\,ms, the Newton--Euler step is
\begin{equation}
\begin{aligned}
\bm\Omega_{t+1}&=\bm\Omega_t+\Delta t\,\big[\bm R_t\hat{\bm\alpha}_t-\bm I_t^{-1}(\bm\Omega_t\times\bm I_t\bm\Omega_t)\big],\\
\bm v^{c}_{t+1}&=\bm v^{c}_t+\Delta t\,(\bm R_t\hat{\bm f}_t-9.81\,\bm e_z).
\end{aligned}
\label{eq:newton_euler}
\end{equation}
Pose is integrated with step-averaged velocities to match the simulator's substeps under constant acceleration; at zero predicted contact, the object falls freely.

\textbf{Model fitting.}
We fit $\omega$ with a Huber loss ($4\times$ weight on object dimensions) on 8-step autoregressive windows (0.16\,s) feeding $f_\omega$'s own predictions back, keeping the model accurate over multi-step rollouts.
Windows come from replay buffer $\mathcal{B}$ and \emph{reference replays} (noisy reference rollouts covering motions before the policy tracks them).

\subsection{Policy Learning through World-Model Gradients}\label{sec:bptt}
Each update freezes $\omega$ and imagines $H=16$-step rollouts (0.32\,s) from 2,048 states in $\mathcal{B}$: the policy acts on predicted noisy observations $\bm a_h=\pi_\theta(\hat{\bm o}_h+\bm\eta_h,\bm g_h)$, $f_\omega$ predicts $\hat{\bm s}_{h+1}$, and Eq.~\eqref{eq:reward} gives $\hat r_{h+1}$.
To keep termination differentiable, failure $d_t$ becomes survival probability $S(\hat{\bm s})=\prod_{E}\big[1-\mathrm{sig}\big((E(\hat{\bm s})-\bar E)/(0.04\,\bar E)\big)\big]$ over $E\in\{E_p,E_R,E_w\}$ with thresholds $\bar E$.
With $\hat c_0=1$ and $\hat c_{h+1}=\hat c_h S(\hat{\bm s}_{h+1})$, the policy maximizes
\begin{equation}
\hat J(\theta)=\mathbb{E}\Big[\sum_{h=0}^{H-1}\gamma^h\hat c_h m_h\tilde r_{h+1}+\gamma^H\hat c_H m_H V_\psi(\hat{\bm s}_H)\Big],
\label{eq:imagined_return}
\end{equation}
where $m_h\in\{0,1\}$ masks steps past the reference, $\tilde r_{h+1}$ triples object-error weights in $\hat r_{h+1}$, and $V_\psi$ bootstraps beyond step $H$.
Backpropagation through time computes $\nabla_\theta\hat J$ through $f_\omega$, SDF $\phi$ and the perception model; we clip the batch gradient, update $\theta$ with Adam and evaluate its exponential moving average (EMA).
The critic $V_\psi$ is fit on these rollouts to survival-weighted $\mathrm{TD}(\lambda)$ targets ($\lambda=0.95$).

\subsection{Policy Learning through Simulator Gradients}\label{sec:sim}
Toccata-Sim keeps Eq.~\eqref{eq:imagined_return} but replaces $f_\omega$ with the same MuJoCo model in a modified NablaEngine~\cite{nablaengine} returning exact adjoint gradients across substeps and contacts; collection and evaluation still use MuJoCo Warp.
Its policy update follows \nablamimic{}~\cite{nablamimic}.
Free of compounding model error, it rolls out $H=32$ steps from 8,192 states and bounds $V_\psi$ by the maximum attainable return.
Because exact contact-switch gradients are heavy-tailed, this update has two safeguards: first, each backward step scales every sample's action gradient to at most $\chi=3$ times the batch median norm, preventing rare spikes from dominating.
Second, clipped gradients $\bm\nu_h=\partial\hat J/\partial\bm a_h$ form action targets $\bm a_h+\delta\,\bm\nu_h/\mathrm{RMS}(\bm\nu)$ (batch root mean square $\mathrm{RMS}(\bm\nu)$; $\delta=0.1$ decaying with learning rate), onto which $\pi_\theta$ is regressed via squared error (16 Adam steps) to bound updates in action space~\cite{pods}.

\subsection{Data Collection and Training Loop}\label{sec:loop}
\textbf{Collection.}
About 3,840 parallel environments, split evenly across training trajectories, execute $\mathrm{clip}(\bm a_t+\bm\epsilon_t,-1,1)$ with exploration noise $\bm\epsilon_t\sim\mathcal{N}(\bm 0,0.1^2\bm I)$ and store the last 300 steps per environment in $\mathcal{B}$.

\textbf{Start states.}
Uniform starts waste rollouts on phases the policy already tracks, so failure-rate starts (FRS) focus episodes where tracking fails.
Each trajectory is split into $n_i$ bins of 25 steps (0.5\,s) with moving-average failure rates $\mu_b$; because failures originate earlier, we sample bin $b$ with probability $0.9\,\tilde\mu_b/\sum_{b'}\tilde\mu_{b'}+0.1/n_i$, where $\tilde\mu_b=\sum_{j=0}^{4}0.8^{j}\mu_{b+j}$ looks ahead.
Episodes start from a \emph{settled anchor} in the chosen bin (the reference held under position control for 20 steps to remove retargeting penetrations).
Because settled anchors place fingers near contact and policy updates roll out from states these episodes visit, neither variant needs a gradient before touch, where the simulator's object gives none.
As Toccata-WM's conservative default (Sec.~\ref{sec:settings}), a \emph{capped mixture} instead draws half the bins uniformly and the rest from low-return bins, capped at $5\times$ the uniform share.

\textbf{Training loop.}
Each iteration advances every environment by 1.5 steps on average in a parallel thread, takes 25 Adam steps on $f_\omega$ and performs three policy updates (Toccata-Sim: one update, no model fitting).

\section{EXPERIMENTS}

\begin{figure*}[t]
\centering
\includegraphics[width=\textwidth]{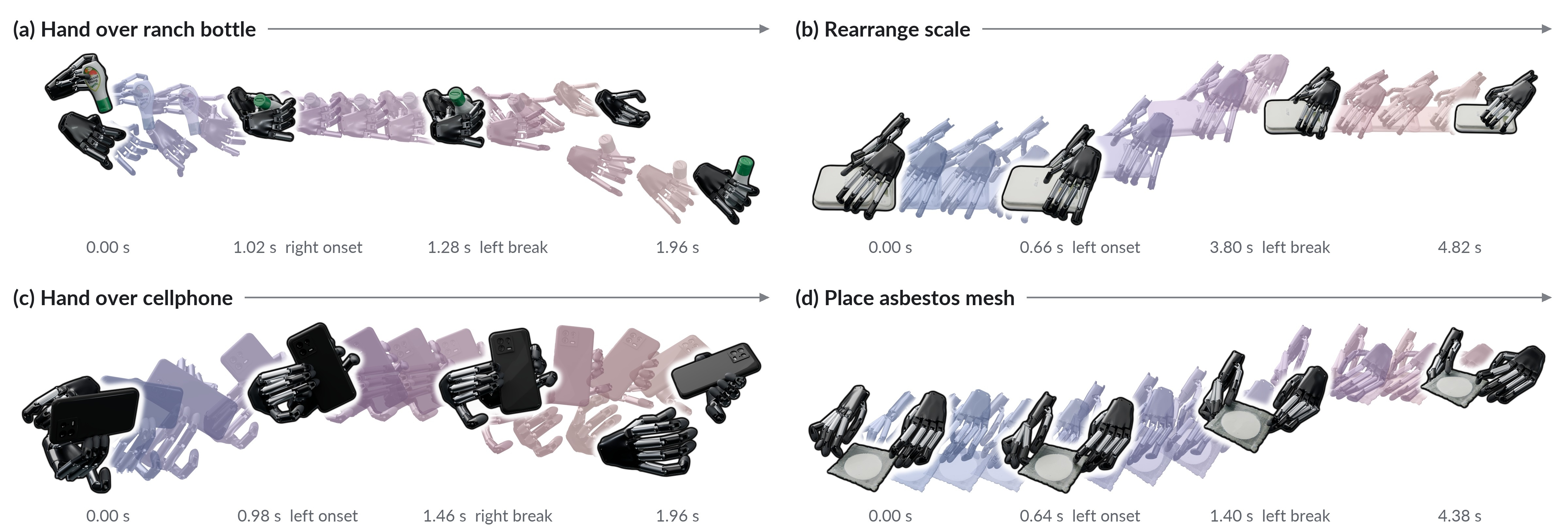}
\caption{Toccata-WM policies tracking bimanual Hard-50 references in simulation, with outlined keyframes labelled by time and per-hand contact event and intermediate states tinted from blue to pink as time advances.}
\label{fig:qualitative}
\end{figure*}

\subsection{Experimental Settings}\label{sec:settings}
\textbf{Benchmark.}
We evaluate on 1,944 physically feasible trajectories (1,855 single-hand, 89 bimanual) across 107 rigid objects from OakInk2~\cite{oakink2} and HOT3D~\cite{hot3d}, retargeted to the Wuji hand: 1,425 training trajectories (nested subsets of 20, 50, 200 and 500) and two zero-shot levels, L2 (158 unseen trajectories of training objects) and L3 (361 trajectories of 20 held-out objects).
Hard-50 holds the 50 bimanual training trajectories with the largest object motion, Probe-40 holds 40 training trajectories for gradient and multi-GPU analyses, and 20 L2 trajectories form the fine-tuning set.

\textbf{Baselines.}
All baselines share Toccata's simulator, observations, reward, randomization and networks.
The reinforcement learning baselines are PPO~\cite{ppo} (uniform starts), PPO + FRS (BeyondMimic's starts~\cite{beyondmimic}) and DexMimic~\cite{dexmimic} (value-guided reset allocation).
PPO on Toccata-WM's world model replaces backpropagation with PPO on imagined rollouts, isolating the gradient estimator.
SuperMimic~\cite{supermimic} runs unchanged (direct object head, raw retargeted starts), and SHAC~\cite{shac} backpropagates unclipped exact MuJoCo MJX gradients~\cite{mujoco} with a critic-truncated horizon.

\textbf{Protocol and metrics.}
Unless noted, every run trains on one NVIDIA RTX PRO 5000 GPU under a fixed budget: 6,000 PPO updates ($\approx$4,100 environments), 11,000--24,000 Toccata-WM iterations (6,000 for fine-tuning) or, for Toccata-Sim, 6 GPU-hours (GPU-h; 12 on Hard-50, the fine-tuning set, Inspire and Shadow, 24 on Probe-40).
By default, Toccata-WM uses the capped mixture and $H=16$ (conservative, as FRS and longer horizons score higher; Secs.~\ref{sec:mechanism}--\ref{sec:components}), while Toccata-Sim uses FRS and $H=32$.
We evaluate final policies (EMA for Toccata) over 50 rollouts per trajectory from frame 0 under randomized physics and simulated perception, using five seeds for Toccata on Hard-50 and fine-tuning (and Toccata-WM at $N\ge 500$) and three elsewhere.
A rollout succeeds if time-averaged object rotation, object translation, keypoint and fingertip errors stay below $30^\circ$, 3\,cm, 8\,cm and 6\,cm until the reference ends; strict success halves the object thresholds.
SR is success rate, $E_r$, $E_t$, $E_j$ and $E_{ft}$ are those four mean errors on successful rollouts, and FastFail is the fraction failing in the first quarter.
Compute (GPU-h) includes Toccata-WM's model fitting and reference replays; compute to reach a target SR is where the in-training curve first crosses it, averaged over seeds.

\textbf{Real-world platform.}
A 20-DoF Wuji Hand 1 is mounted on a 7-DoF KUKA LBR iiwa arm.

\begin{table*}[t]
\centering
\caption{Tracking performance and training compute on Hard-50}
\label{tab:hard50}
\footnotesize
\setlength{\tabcolsep}{3.3pt}
\renewcommand{\arraystretch}{1.0}
\begin{threeparttable}
\begin{tabular}{l|cc|cccc|c|c}
\thickrule
\rowcolor{tbHead} Method & SR$\uparrow$ (\%) & Strict SR$\uparrow$ (\%) & $E_r\downarrow$ (rad) & $E_t\downarrow$ (mm) & $E_j\downarrow$ (mm) & $E_{ft}\downarrow$ (mm) & FastFail$\downarrow$ (\%) & GPU-h$\downarrow$ \\
\hline
\rowcolor{tbRef} PPO~\cite{ppo} & 46.4\sd{0.6}{} & 32.9\sd{0.8}{} & 0.171\sd{0.004}{} & 11.2\sd{0.1}{} & 20.5\sd{1.1}{} & 20.4\sd{1.1}{} & 36.4\sd{1.3}{} & 28.2\sd{0.6}{} \\
PPO + FRS~\cite{beyondmimic} & 42.9\sd{1.1}{\down{3.5}} & 26.8\sd{0.7}{\down{6.2}} & 0.184\sd{0.006}{\upbad{0.013}} & 12.1\sd{0.4}{\upbad{0.9}} & 21.3\sd{0.6}{\upbad{0.7}} & 20.8\sd{0.6}{\upbad{0.4}} & 35.3\sd{0.8}{\dngood{1.1}} & 27.6\sd{0.4}{\nochg{1.0$\times$}} \\
DexMimic~\cite{dexmimic} & 43.0\sd{3.5}{\down{3.5}} & 30.3\sd{2.6}{\down{2.6}} & 0.178\sd{0.003}{\upbad{0.007}} & 10.7\sd{0.6}{\dngood{0.6}} & 22.2\sd{0.6}{\upbad{1.6}} & 21.9\sd{0.6}{\upbad{1.6}} & 35.8\sd{0.8}{\dngood{0.6}} & 27.9\sd{0.0}{\nochg{1.0$\times$}} \\
PPO on Toccata-WM\textquoteright s world model$^{*}$ & 32.9\sd{1.9}{\down{13.5}} & 28.6\sd{1.8}{\down{4.3}} & 0.126\sd{0.001}{\dngood{0.045}} & 9.0\sd{0.3}{\dngood{2.2}} & \sota{12.9}\sd{0.3}{\dngood{7.6}} & \sota{12.7}\sd{0.6}{\dngood{7.7}} & 45.9\sd{1.1}{\upbad{9.5}} & 17.2\sd{1.8}{\dngood{1.6$\times$}} \\
SuperMimic~\cite{supermimic} & 11.9\sd{1.6}{\down{34.5}} & 7.2\sd{1.2}{\down{25.7}} & 0.212\sd{0.026}{\upbad{0.041}} & 11.3\sd{0.3}{\upbad{0.1}} & 28.2\sd{1.9}{\upbad{7.7}} & 28.1\sd{1.6}{\upbad{7.8}} & 59.7\sd{0.7}{\upbad{23.2}} & 12.9\sd{1.0}{\dngood{2.2$\times$}} \\
\ours{} with direct object head$^{\ddagger}$ & 48.7\sd{1.2}{\up{2.3}} & 45.9\sd{0.7}{\up{13.0}} & 0.127\sd{0.006}{\dngood{0.044}} & 6.1\sd{0.4}{\dngood{5.1}} & 21.6\sd{1.3}{\upbad{1.1}} & 21.7\sd{1.4}{\upbad{1.3}} & \second{28.7}\sd{1.6}{\dngood{7.8}} & \sota{6.3}\sd{0.0}{\dngood{4.5$\times$}} \\
\rowcolor{tbOurs} \ours{} & \sota{52.1}\sd{1.4}{\up{5.6}} & \sota{50.1}\sd{1.2}{\up{17.2}} & \second{0.120}\sd{0.002}{\dngood{0.051}} & \second{5.9}\sd{0.3}{\dngood{5.4}} & 21.4\sd{0.7}{\upbad{0.9}} & 21.5\sd{0.7}{\upbad{1.2}} & \sota{27.6}\sd{0.9}{\dngood{8.9}} & 15.1\sd{2.2}{\dngood{1.9$\times$}} \\
\rowcolor{tbOurs} \oursim{} & \second{50.2}\sd{0.6}{\up{3.7}} & \second{49.4}\sd{0.6}{\up{16.5}} & \sota{0.089}\sd{0.001}{\dngood{0.082}} & \sota{3.8}\sd{0.1}{\dngood{7.4}} & \second{15.7}\sd{0.2}{\dngood{4.8}} & \second{15.8}\sd{0.3}{\dngood{4.6}} & 31.8\sd{0.5}{\dngood{4.6}} & \second{12.6}\sd{0.0}{\dngood{2.2$\times$}} \\
\thickrule
\end{tabular}
\begin{tablenotes}[flushleft]\scriptsize
\item Superscripts: change from PPO (grey row), orange better and blue worse; GPU-h as a ratio. Subscripts: standard deviation over three seeds per baseline and five for \ours{} and \oursim{}. $^{*}$Errors are averaged over successful rollouts only, which for this method concentrate on easier trajectories. $^{\ddagger}$Trained for 12,000 instead of 24,000 iterations.
\end{tablenotes}
\end{threeparttable}
\end{table*}

\begin{figure*}[t]
\centering
\includegraphics[width=\textwidth]{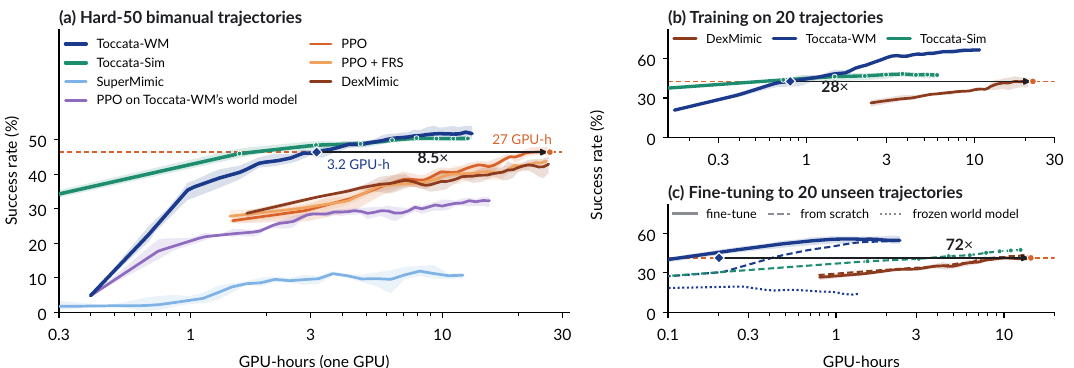}
\caption{Success rate against training compute on one GPU for (a) Hard-50, (b) 20 training trajectories and (c) fine-tuning to 20 unseen trajectories from policies trained on all 1,425 (Toccata-Sim trained from scratch), with arrows marking where Toccata-WM first reaches the final success of PPO in (a) or DexMimic in (b) and (c).}
\label{fig:compute}
\end{figure*}

\subsection{Does Toccata Improve Tracking Success and Training Efficiency over Reinforcement Learning?}\label{sec:main}
On Hard-50 (Table~\ref{tab:hard50}; rollouts in Fig.~\ref{fig:qualitative}), Toccata-WM achieves the highest success and strict success at far less compute than PPO, and Toccata-Sim surpasses PPO with the lowest object errors at even less compute; both pass PPO's final success much sooner (Fig.~\ref{fig:compute}(a)).
Their lead widens under the strict criterion because gradients through object dynamics guide millimeter-scale corrections that noisy sampled returns barely resolve.
Neither PPO + FRS nor DexMimic improves on PPO: both change where PPO samples rather than sample informativeness, while sampled-gradient variance grows with 52 bimanual joints and randomized dynamics~\cite{suh2022}.
PPO on Toccata-WM's world model falls below PPO, confirming the model helps only through its gradients.
SuperMimic fails early without the contact-wrench head and settled starts, whereas Toccata-WM beats every PPO variant even with a direct object head and half the iterations.

\begin{table*}[t]
\centering
\caption{Training on nested subsets of $N$ trajectories: success on the training set and zero-shot on L2 and L3, and training compute in total and to reach DexMimic's final success}
\label{tab:scale}
\footnotesize
\setlength{\tabcolsep}{5pt}
\renewcommand{\arraystretch}{1.02}
\begin{threeparttable}
\begin{tabular}{c|l|cccc|cc}
\thickrule
\rowcolor{tbHead} & & \multicolumn{4}{c|}{SR$\uparrow$ (\%)} & \multicolumn{2}{c}{GPU-h$\downarrow$} \\
\rowcolor{tbHead} \multirow{-2}{*}{$N$} & \multirow{-2}{*}{Method} & Train & Strict & L2 & L3 & Total & To ref.\ SR \\
\hline
\rowcolor{tbRef} & DexMimic~\cite{dexmimic} & 41.9\sd{3.2}{} & 29.4\sd{2.3}{} & \second{12.1}\sd{1.1}{} & \second{18.6}\sd{0.3}{} & 23.1\sd{1.7}{} & 22.3\sd{1.7}{} \\
\rowcolor{tbOurs} & \ours{} & \sota{65.7}\sd{0.9}{\up{23.7}} & \sota{53.5}\sd{1.1}{\up{24.1}} & 9.0\sd{1.0}{\down{3.1}} & 13.5\sd{1.2}{\down{5.0}} & \second{10.8}\sd{0.1}{\dngood{2.1$\times$}} & \second{0.80}\sd{0.25}{\dngood{28$\times$}} \\
\rowcolor{tbOurs} \multirow{-3}{*}{20} & \oursim{} & \second{47.5}\sd{1.8}{\up{5.6}} & \second{37.1}\sd{2.1}{\up{7.7}} & \sota{14.1}\sd{0.7}{\up{1.9}} & \sota{19.9}\sd{0.8}{\up{1.4}} & \sota{6.0}\sd{0.2}{\dngood{3.9$\times$}} & \sota{0.71}\sd{0.06}{\dngood{31$\times$}} \\
\hline
\rowcolor{tbRef} & DexMimic~\cite{dexmimic} & 32.1\sd{0.7}{} & 20.0\sd{0.6}{} & \second{13.5}\sd{0.2}{} & \second{18.5}\sd{0.6}{} & 24.6\sd{1.3}{} & 23.6\sd{1.3}{} \\
\rowcolor{tbOurs} & \ours{} & \sota{49.1}\sd{1.3}{\up{16.9}} & \sota{39.5}\sd{0.8}{\up{19.5}} & 11.7\sd{1.1}{\down{1.8}} & 15.8\sd{0.3}{\down{2.7}} & \second{11.7}\sd{0.0}{\dngood{2.1$\times$}} & \second{0.97}\sd{0.08}{\dngood{24$\times$}} \\
\rowcolor{tbOurs} \multirow{-3}{*}{50} & \oursim{} & \second{38.1}\sd{0.8}{\up{5.9}} & \second{32.3}\sd{0.5}{\up{12.3}} & \sota{14.9}\sd{0.5}{\up{1.4}} & \sota{19.7}\sd{0.3}{\up{1.2}} & \sota{6.0}\sd{0.0}{\dngood{4.1$\times$}} & \sota{0.64}\sd{0.03}{\dngood{37$\times$}} \\
\hline
\rowcolor{tbRef} & DexMimic~\cite{dexmimic} & 26.0\sd{1.0}{} & 15.4\sd{1.8}{} & \second{14.1}\sd{1.2}{} & \second{18.8}\sd{0.5}{} & 58.4\sd{1.3}{} & 56.2\sd{1.3}{} \\
\rowcolor{tbOurs} & \ours{} & \sota{38.0}\sd{0.3}{\up{12.1}} & \sota{29.1}\sd{0.8}{\up{13.7}} & 11.9\sd{0.0}{\down{2.2}} & 16.4\sd{0.7}{\down{2.4}} & \second{17.2}\sd{0.7}{\dngood{3.4$\times$}} & \second{2.80}\sd{0.16}{\dngood{20$\times$}} \\
\rowcolor{tbOurs} \multirow{-3}{*}{200} & \oursim{} & \second{30.8}\sd{0.5}{\up{4.8}} & \second{25.5}\sd{0.4}{\up{10.1}} & \sota{14.9}\sd{0.3}{\up{0.8}} & \sota{20.1}\sd{0.4}{\up{1.3}} & \sota{5.8}\sd{0.1}{\dngood{10.1$\times$}} & \sota{0.60}\sd{0.03}{\dngood{93$\times$}} \\
\hline
\rowcolor{tbRef} & DexMimic~\cite{dexmimic} & \second{22.0}\sd{0.1}{} & \second{13.9}\sd{0.1}{} & \sota{15.3}\sd{0.7}{} & \sota{19.9}\sd{0.2}{} & 86.7\sd{2.0}{} & 82.7\sd{2.0}{} \\
 & SuperMimic~\cite{supermimic} & 14.0\sd{0.3}{\down{8.0}} & 10.5\sd{0.4}{\down{3.4}} & 12.7\sd{0.5}{\down{2.6}} & 16.6\sd{0.6}{\down{3.3}} & \second{30.0}\sd{0.0}{\dngood{2.9$\times$}} & --$^{a}$ \\
\rowcolor{tbOurs} \multirow{-3}{*}{500} & \ours{}$^{b}$ & \sota{35.2}\sd{1.1}{\up{13.2}} & \sota{27.8}\sd{0.6}{\up{13.9}} & \second{15.2}\sd{0.8}{\down{0.1}} & \second{18.2}\sd{0.4}{\down{1.7}} & \sota{15.7}\sd{0.7}{\dngood{5.5$\times$}} & \sota{4.90}\sd{0.07}{\dngood{17$\times$}} \\
\hline
\rowcolor{tbRef} & DexMimic~\cite{dexmimic} & 20.4 & 12.4 & 16.3 & \sota{20.3} & 172.2 & 163.7 \\
\rowcolor{tbOurs} \multirow{-2}{*}{1,425} & \ours{}$^{b}$ & \sota{32.3}\sd{0.5}{\up{11.9}} & \sota{24.7}\sd{0.6}{\up{12.4}} & \sota{17.7}\sd{0.8}{\up{1.3}} & 19.9\sd{0.7}{\down{0.4}} & \sota{33.0}\sd{0.6}{\dngood{5.2$\times$}} & \sota{12.7}$^{c}$\sd{0.2}{\dngood{13$\times$}} \\
\thickrule
\end{tabular}
\begin{tablenotes}[flushleft]\scriptsize
\item Superscripts: change from DexMimic (grey row) at the same $N$. To ref.\ SR: compute at which the in-training success first reaches DexMimic's final value. Subscripts: standard deviation over three seeds (\ours{}: five from 500 trajectories; DexMimic: one at 1,425). $^{a}$Not reached. $^{b}$With FRS and $H{=}32$. $^{c}$Two of five seeds.
\end{tablenotes}
\end{threeparttable}
\end{table*}

\subsection{Does Toccata Scale and Learn a Transferable Interaction Prior?}\label{sec:scale}
Across all training scales (Table~\ref{tab:scale}), Toccata-WM leads DexMimic in training success and reaches DexMimic's final success far sooner (Fig.~\ref{fig:compute}(b)); evaluated up to 200 trajectories, Toccata-Sim matches that level even faster at nearly constant compute because it needs no reference replays, whereas Toccata-WM's compute grows with replay collection.
Training success drops for all methods as a fixed policy and budget span more motions; adopting FRS and $H=32$ at $N\ge 500$ recovers part of this drop for Toccata-WM (Secs.~\ref{sec:mechanism}--\ref{sec:components}).
Zero-shot, Toccata-WM scales faster than DexMimic, surpassing it on L2 at 1,425 trajectories and nearly matching it on L3, while Toccata-Sim surpasses DexMimic on both L2 and L3.
Grouping held-out trajectories by motion similarity to training data shows that zero-shot success concentrates in the closest fifth, where capped-mixture Toccata-WM narrows its gap to DexMimic from 15 to 6 percentage points as data grow.
This reflects world-model coverage: Toccata-WM trains on model-predicted states that broaden with $N$, whereas Toccata-Sim trains on simulator states and generalizes zero-shot even at small $N$.
Fine-tuned on 20 unseen trajectories, 1,425-trajectory Toccata-WM (capped mixture) reaches fine-tuned DexMimic's final success far sooner, and both Toccata variants from scratch still surpass that level sooner (Fig.~\ref{fig:compute}(c)).
Freezing the world model fails (Fig.~\ref{fig:compute}(c)), as its object prediction error stays near 10\,mm on the new trajectories versus 0.7\,mm when adapted: the transferable prior resides in the world model as much as in the policy.

\begin{table}[t]
\centering
\caption{Ablations of Toccata-WM at 200 trajectories (12,000 iterations) and of Toccata-Sim at 20 trajectories (6 GPU-hours)}
\label{tab:ablation}
\footnotesize
\setlength{\tabcolsep}{3pt}
\renewcommand{\arraystretch}{0.98}
\begin{threeparttable}
\begin{tabular}{l|cc|c}
\thickrule
\rowcolor{tbHead} Variant & SR$\uparrow$ (\%) & Strict$\uparrow$ (\%) & FastFail$\downarrow$ (\%) \\
\hline
\rowcolor{tbRef} \ours{} ($H{=}16$) & \sota{35.1}\sd{0.5}{} & \second{25.7}\sd{1.7}{} & \sota{40.7}\sd{0.2}{} \\
\hline
Stop gradients at switches & 27.7\sd{0.5}{\down{7.4}} & 18.9\sd{0.6}{\down{6.9}} & 46.9\sd{1.2}{\upbad{6.2}} \\
Critic takeover, $\chi{=}3$ & 24.2\sd{0.8}{\down{10.9}} & 17.4\sd{0.5}{\down{8.3}} & 52.5\sd{2.0}{\upbad{11.8}} \\
Critic takeover, $\chi{=}10$ & 33.4\sd{0.2}{\down{1.6}} & 24.5\sd{0.4}{\down{1.3}} & 43.4\sd{1.1}{\upbad{2.7}} \\
Mix in zeroth-order gradients & 31.9\sd{0.2}{\down{3.1}} & 20.0\sd{1.5}{\down{5.7}} & 43.4\sd{0.9}{\upbad{2.7}} \\
No critic bootstrap & 28.3\sd{0.3}{\down{6.7}} & 25.1\sd{0.0}{\down{0.6}} & 45.7\sd{0.3}{\upbad{5.0}} \\
\hline
No physics context $\bm\xi$ & 31.2\sd{0.3}{\down{3.9}} & 22.6\sd{0.1}{\down{3.2}} & 46.0\sd{0.4}{\upbad{5.2}} \\
No shape code $\bm z$ & 34.3\sd{0.7}{\down{0.8}} & 25.6\sd{0.6}{\down{0.2}} & \second{41.4}\sd{0.6}{\upbad{0.7}} \\
\hline
DexMimic\textquoteright s reward~\cite{dexmimic} & 30.2\sd{0.4}{\down{4.9}} & 21.6\sd{0.1}{\down{4.2}} & 47.1\sd{0.5}{\upbad{6.4}} \\
No SDF term or broad kernel & \second{34.6}\sd{0.6}{\down{0.5}} & \sota{27.8}\sd{0.6}{\up{2.0}} & 41.5\sd{0.8}{\upbad{0.8}} \\
\hline
Exact pose & 28.6\sd{0.3}{\down{6.5}} & 19.7\sd{0.6}{\down{6.0}} & 44.3\sd{0.7}{\upbad{3.5}} \\
I.i.d.\ pose noise & 29.0\sd{0.7}{\down{6.1}} & 20.9\sd{0.6}{\down{4.8}} & 43.9\sd{1.4}{\upbad{3.1}} \\
\thickrule
\rowcolor{tbRef} \oursim{} ($N{=}20$) & \sota{47.5}\sd{1.8}{} & \sota{37.1}\sd{2.1}{} & \sota{29.3}\sd{0.8}{} \\
\hline
No action targets & \second{46.1}\sd{2.4}{\down{1.4}} & \second{34.2}\sd{2.6}{\down{2.9}} & \second{29.6}\sd{0.5}{\upbad{0.3}} \\
No per-sample clipping & 27.8\sd{1.3}{\down{19.7}} & 21.7\sd{1.7}{\down{15.4}} & 41.4\sd{0.1}{\upbad{12.1}} \\
Neither & 3.2\sd{0.9}{\down{44.3}} & 2.9\sd{0.3}{\down{34.2}} & 54.1\sd{3.9}{\upbad{24.8}} \\
\thickrule
\end{tabular}
\begin{tablenotes}[flushleft]\scriptsize
\item Superscripts: change from the grey row of each block; subscripts: standard deviation over three seeds. $\chi$: per-sample gradients above $\chi$ times the batch median are replaced by the critic's gradient. Without action targets, \oursim{} ascends the clipped gradient directly.
\end{tablenotes}
\end{threeparttable}
\end{table}

\subsection{Why Do Physics Simulation Gradients Pass through Contact?}\label{sec:mechanism}
\textbf{Smoothed and clipped gradients.}
On held-out Probe-40 transitions, Toccata-WM predicts object position 0.16\,s ahead with a 1.25\,mm median error, 12.5$\times$ below a static-object baseline and 30\% below a direct object head at equal updates, confirming that Newton--Euler integration isolates contact dynamics cleanly.
Across all five contact phases (free motion, onset, sustained contact, break and slip), the model's action gradients align with randomized-smoothing (Gaussian-perturbed) simulator gradients: the sampling-noise-corrected cosine has a median of 0.89 in free motion and 0.59--0.70 across the four contact phases, so the model supplies contact-smoothed gradients without sampling.
Unclipped exact gradients fail across contact: SHAC stays below 1\% success on Probe-40, whereas Toccata-Sim, with per-sample clipping, reaches eight-GPU PPO's final success with 18$\times$ less compute and ends above it (Toccata-WM: 19$\times$, including collection).
In Table~\ref{tab:ablation}, removing per-sample clipping sharply hurts Toccata-Sim, removing action targets hurts slightly, and removing both collapses training, confirming that clipping stabilizes exact gradients~\cite{nablamimic}.

\textbf{Horizon and gradient path.}
At $N=200$, Toccata-WM's success rises with $H$, from 26.8\% at $H=8$ to 39.0\% at $H=32$ and 40.6\% at $H=64$, as longer windows credit grasping actions whose effects appear later.
The critic bootstrap supplies part of this credit: removing it costs 4.0 points at $H=32$ (35.0\%) and more at $H=16$ (Table~\ref{tab:ablation}).
In Table~\ref{tab:ablation}, stopping gradients at contact switches lowers success, confirming those gradients carry signal, while critic takeover (replacing large per-sample gradients with critic gradients) and zeroth-order mixing only hurt, showing world-model smoothing needs no extra protection.

\subsection{How Do Toccata's Components Contribute?}\label{sec:components}
In Table~\ref{tab:ablation}, removing physics context $\bm\xi$ from $f_\omega$ hurts more than removing shape code $\bm z$, because mass, friction and delays are invisible in a single state whereas contact states partly reflect geometry.
DexMimic's 19-term reward~\cite{dexmimic} lowers success because its contact-force and power terms are absent from $f_\omega$ and enter imagination only via proxies.
Removing the SDF term and broad kernel changes success little, since settled starts already place fingers near contact so pre-contact gradients are rarely needed.
Training with exact poses or i.i.d.\ pose noise instead of the perception model lowers success, leaving the policy unprepared for evaluation latency, bias and occlusion.
Across start distributions in Toccata-WM ($N\in\{20,50,200,500\}$, three seeds), FRS score highest from $N=50$ onward (0.5--1.5 points above uniform) and value-guided starts~\cite{dexmimic} lowest at every scale (0.8--4.2 points below), as they rank states via an imagined critic rather than simulator failures.

\begin{table}[t]
\centering
\caption{Success on the 19 common trajectories with one policy per hand, and training compute averaged over the four hands}
\label{tab:hands}
\footnotesize
\setlength{\tabcolsep}{3pt}
\renewcommand{\arraystretch}{1.02}
\begin{threeparttable}
\begin{tabular}{l|cccc|c}
\thickrule
\rowcolor{tbHead} & \multicolumn{4}{c|}{SR$\uparrow$ (\%)} & \\
\rowcolor{tbHead} \multirow{-2}{*}{Method} & Wuji & Inspire & Shadow & Allegro & \multirow{-2}{*}{GPU-h$\downarrow$} \\
\hline
\rowcolor{tbRef} DexMimic~\cite{dexmimic} & 44.1\sd{3.4}{} & 32.0\sd{0.2}{} & 29.9\sd{3.3}{} & 31.6\sd{1.9}{} & 16.8\sd{0.5}{} \\
\rowcolor{tbOurs} \ours{} & \sota{69.1}\sd{0.9}{\up{25.0}} & \sota{46.3}\sd{0.9}{\up{14.3}} & \sota{38.5}\sd{0.5}{\up{8.7}} & \sota{48.5}\sd{1.7}{\up{16.9}} & \second{10.6}\sd{0.0}{\dngood{1.6$\times$}} \\
\rowcolor{tbOurs} \oursim{} & \second{50.0}\sd{1.9}{\up{5.9}} & \second{35.7}\sd{1.3}{\up{3.7}} & \second{35.5}\sd{0.8}{\up{5.7}} & \second{47.9}\sd{2.0}{\up{16.3}} & \sota{8.2}\sd{0.1}{\dngood{2.0$\times$}} \\
\thickrule
\end{tabular}
\begin{tablenotes}[flushleft]\scriptsize
\item Superscripts: change from DexMimic (grey row); subscripts: standard deviation over three seeds. Wuji: the policies of Table~\ref{tab:scale} at $N=20$, trained on all 20.
\end{tablenotes}
\end{threeparttable}
\end{table}

\subsection{How Does Toccata Perform across Dexterous Hands?}\label{sec:hands}
We train one policy per hand on Wuji, Inspire (6 actuated joints, coupled fingers), Shadow (20 joints) and Allegro (four fingers, 16 joints) using the 19 trajectories of Table~\ref{tab:scale} ($N=20$) feasible for all four hands after retargeting (Fig.~\ref{fig:teaser}, right).
Hyperparameters are shared, except on the three new hands Toccata-WM bounds its critic and Toccata-Sim uses $H=16$ with $\mathrm{TD}(\lambda)$ actor returns ($\lambda=0.95$).
Both variants beat DexMimic on every hand at much less compute (Table~\ref{tab:hands}), Toccata-WM by a wide margin, showing smoothed or clipped gradients transfer across hands.

\begin{figure*}[t]
\centering
\includegraphics[width=\textwidth]{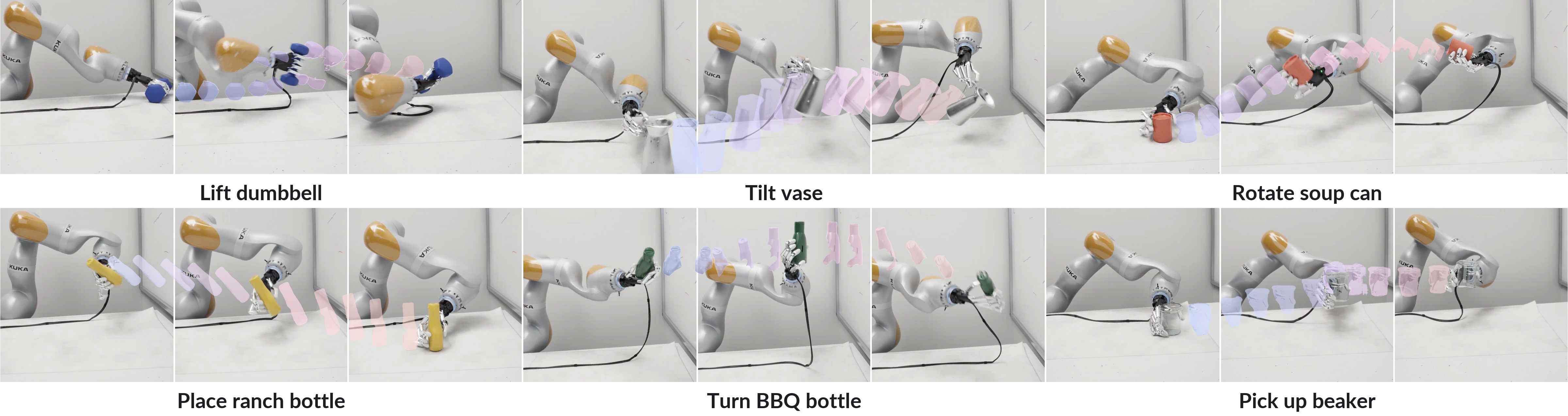}
\caption{Real-world execution of six of the ten tested trajectories (five from HOT3D, bottom right from OakInk2) with Toccata-WM (top row) and Toccata-Sim (bottom row) on a Wuji Hand 1 mounted on a KUKA LBR iiwa, with frames progressing from left to right within each sequence.}
\label{fig:real}
\end{figure*}

\subsection{Does Toccata Transfer to a Real Robot Hand?}\label{sec:real}
We execute ten trajectories on the real-world platform (Fig.~\ref{fig:real}), five from HOT3D and five from OakInk2: Toccata-WM on the HOT3D dumbbell, vase and soup can, and Toccata-Sim on the other seven.
Each rollout is computed in simulation, and the arm and hand replay its wrist poses and finger joint targets open-loop, three times per trajectory.

\textbf{Results.}
Although both variants are trained only in simulation under randomized physics, their rollouts run on the real hand without fine-tuning, and all 30 executions complete the motion without dropping the object.
Each trajectory chains several skills; placing the ranch bottle, for example, involves rotating it upright in the hand, lowering it and setting it on the table.
The contacts planned in simulation thus hold on hardware repeatably, even without object feedback.

\subsection{Where Does Toccata Fail?}\label{sec:failures}
Across all 1,944 trajectories, 1,425-trajectory Toccata-WM (capped mixture) never succeeds on 48\% and always succeeds on 7\%.
Of failed rollouts, 98\% terminate early rather than finishing over an error threshold, and 64\% fail in the first quarter (most often on HOT3D and bimanual motions), pointing to initial grasp acquisition under randomized dynamics, not tracking precision, as the main bottleneck.

\section{CONCLUSION}
Toccata makes physics simulation gradients effective for dexterous hand--object tracking by starting rollouts from settled reference states and either smoothing contact through a contact-wrench world model (Toccata-WM) or clipping exact simulator gradients per sample with action targets (Toccata-Sim).
Across 1,944 trajectories and four hands, both variants surpass reinforcement learning at a fraction of its compute, fine-tune rapidly, improve zero-shot with scale, and confirm gradient alignment across all contact phases.
Beyond open-loop replays on a Wuji Hand 1, evaluation remains in simulation, and most failures occur during initial grasp acquisition under randomized dynamics; future work will deploy Toccata in closed loop on physical hands, improve grasp acquisition, and handle noisier in-the-wild video reconstructions.

\bibliographystyle{IEEEtran}
\bibliography{references}

\end{document}